\documentclass[letterpaper, 10 pt, conference]{ieeeconf}  

\IEEEoverridecommandlockouts                              

\usepackage{graphicx} 
\usepackage{amsmath} 
\usepackage{amssymb}
\usepackage[table]{xcolor}
\usepackage{array}
\usepackage{algpseudocodex}
\usepackage[noadjust]{cite}
\definecolor{beamm_orange}{HTML}{D9EAF3}
\definecolor{beamm_text}{HTML}{2c9ddb}
\usepackage{algorithm}
\usepackage{subcaption}
\usepackage{multirow}
\usepackage{hyperref}
\hypersetup{
    colorlinks=true,
    linkcolor=blue,
    filecolor=magenta,      
    urlcolor=cyan,
    citecolor = blue,
    pdfpagemode=FullScreen,
    }
\usepackage[font=small,labelfont=bf]{caption}
\AtBeginDocument{%
\ifdefined\DIFadd \setlength{\tabcolsep}{1pt}\fi

}

\title{\LARGE \bf
Bayesian Expandable Ambient Magnetic  Mapping: Continual Learning with a Physics-Constrained Bayesian Neural Network}

\author{Aditya Penumarti$^{1}$, Nikhil Iyer$^{2}$, Jane Shin$^{3}$
\thanks{This work was supported by NSF \#2330416 and and the New Faculty
Startup Fund from Seoul National University}
\thanks{$^{1}$Aditya Penumarti is with Mechanical and Aerospace Engineering, 
        University of Florida, Gainesville, FL 32611, USA
        {\tt\small apenumarti@ufl.edu}}%
\thanks{$^{2}$Nikhil Iyer is with the Department of Electrical and Computer Engineering, University of Florida,
        Gainesville, FL 32611, USA
        {\tt\small iyer.h.nikhil@gmail.com}}%
\thanks{$^{3}$Jane Shin is with the Naval Architecture and Ocean Engineering Department, 
        Seoul National University, Seoul, South Korea 08826,
        {\tt\small janeshin@snu.ac.kr}}%
}

\begin{document}

\maketitle
\thispagestyle{empty}
\pagestyle{empty}

\begin{abstract}

Leveraging anomalies and features in magnetic fields offers a passive, high-precision methodology for GNSS-denied navigation in contested environments requiring accurate prior maps. Mapping magnetic fields and their anomalies is challenging to achieve with precision. We introduce \emph{Bayesian expandable ambient magnetic
mapping} (BEAMM), a physics-constrained Bayesian neural network framework for modeling and interpolation of indoor magnetic fields. By explicitly embedding Maxwell's curl-free equations as a hard constraint into the network and deploying a \emph{maximum a posteriori} centered prior with fan-in variance, the presented method supports continual learning through a replay buffer while sacrificing minimal variance and incurring only a fraction of the computational cost of traditional BNN sampling approaches. The framework is validated for accuracy using simulated datasets and physically validated on a ground robot equipped with quantum magnetometers for high-precision mapping, demonstrating smooth domain expansion and real-time evaluation in $55~\mathrm{s}$, achieving a $13.6\times$ speedup. BEAMM shows lower MSE than tiled domain expansion, with an average MSE reduction of $\approx42\%$. Code, videos, and datasets are available at \url{https://beamm-map.github.io}.

\end{abstract}

\section{INTRODUCTION}

Ensuring accurate and reliable localization for autonomous vehicles remains a central challenge for robotic navigation. Although the widely used Global Navigation Satellite System (GNSS) offers sub-meter accuracy for outdoor positioning, its reliability diminishes or becomes inapplicable in certain scenarios, such as indoor navigation or during extended operations in large aerial or underwater spaces. Common workarounds for GNSS signal degradation, such as inertial sensor fusion, suffer from accumulated drift. At the same time, visual data- or feature-based localization methods, such as Simultaneous Localization and Mapping (SLAM), have been successful in indoor navigation but face limitations when distinctive landmarks are scarce or change dynamically \cite{huang_indoor_2023}. 

Magnetic-based navigation (MagNav) offers a favorable solution by exploiting the ubiquitous Earth magnetic field, which is globally available, infrastructure-independent, and resistant to spoofing \cite{canciani_absolute_2016}. Magnetic-based localization leverages the spatial frequency features of the given magnetic field map to estimate position, as demonstrated in both ground-based \cite{storms_magnetic_2010, shockley_ground_2012}, aerial \cite{ canciani_airborne_2017, canciani_magnetic_2022}, and water platforms\cite{quintas_auv_2019,jung_navigation_2020}. Mapping in magnetic navigation is not a new problem; initially, large-scale maps were generated through satellite magnetometry \cite{quinn_joint_1991}. With the advent of small indoor robots, indoor surveys were used as prior maps for GNSS-denied localization \cite{haverinen_global_2009,li_how_2012,angermann_characterization_2012,frassl_magnetic_2013}. Grid-based interpolations are used to make these surveys fine and continuous; however, they are tedious, and an unstructured, organic formulation would yield faster mapping with higher fidelity.

\begin{figure}[!t]
    \centering
    \includegraphics[width=\linewidth]{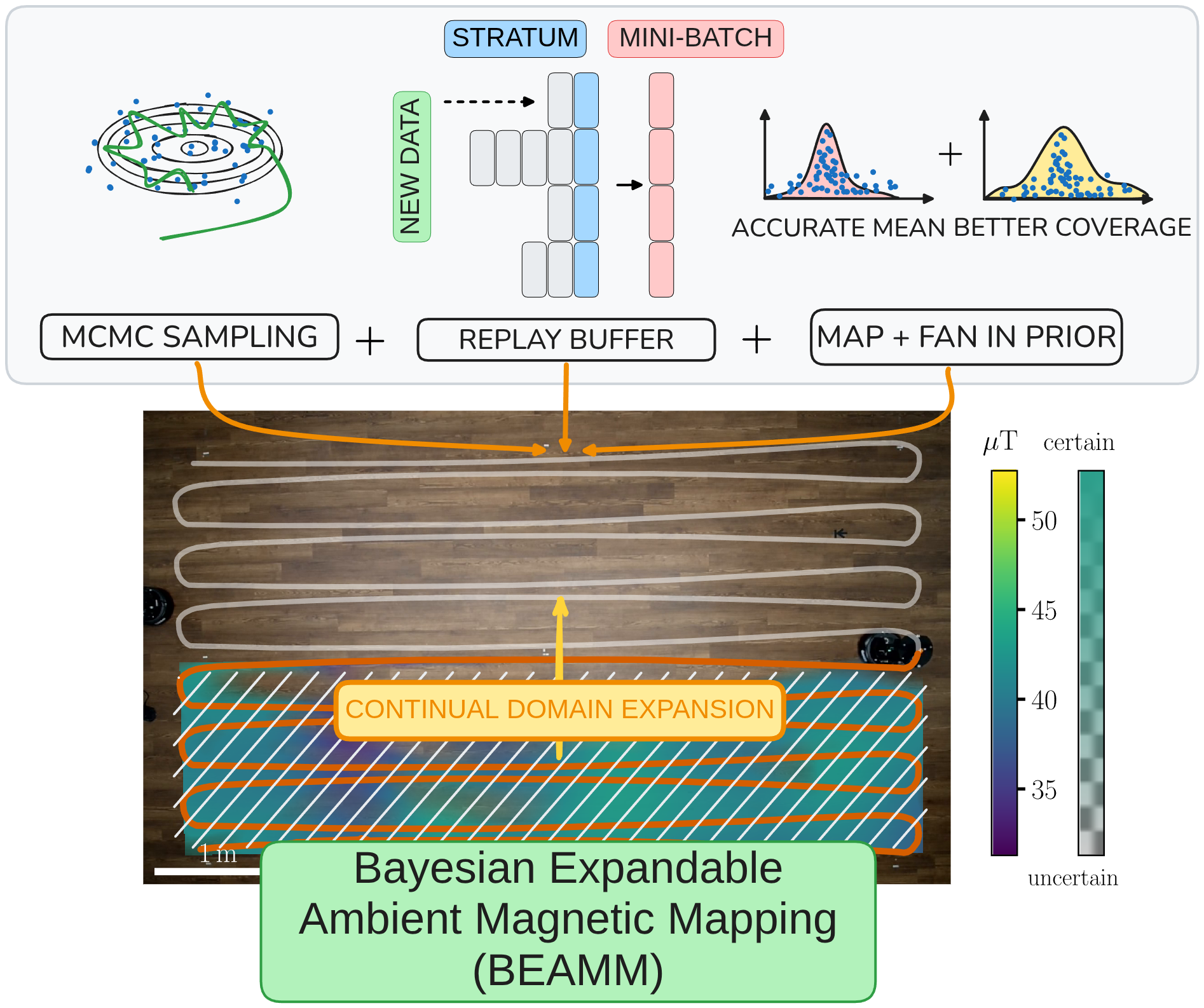}
    \caption{BEAMM combines Monte Carlo posterior sampling for network parameters through an informed hybrid before enabling fast posterior exploration. Additionally, a replay buffer scheme is implemented for continual learning to bound catastrophic forgetting. The combined architecture provides an expandable domain-mapping implementation for ambient magnetic fields.}
    \label{fig:beamm_rep}
    \vspace{-20pt}
\end{figure} 

An unstructured formulation for mapping is not new for other sensing modalities, with SLAM approaches having matured for other modalities \cite{montemerlo_fastslam_2002,mur-artal_orb-slam_2015}; magnetic-field SLAM remains limited by the low spatial resolution of ambient fields \cite{kemppainen_magnetic_2015,lee_magslam_2020}.  Recently, \emph{Gaussian Process}-based approaches have leveraged the curl-free structure of the field to constrain magnetic maps \cite{solin_modeling_2018,kok_scalable_2018,abdul-raouf_large_2024}. These methods fix a basis on a bounded domain or expand by adding local models (tiles or experts) that are regressed separately, so map expansion requires new bases or models.

To overcome retraining constraints and inconsistencies at domain boundaries while providing uncertainty estimates using approximate Bayesian inference, we propose \textbf{B}ayesian \textbf{E}xpandable \textbf{A}mbient \textbf{M}agnetic \textbf{M}apping (BEAMM), a physics‑constrained Bayesian neural network (BNN) whose scalar-potential structure makes the predicted field curl-free by construction. BEAMM continually learns a magnetic field map without a fixed set of basis functions. An architectural overview for BEAMM is given in Fig. \ref{fig:beamm_rep}.

\subsection{Contributions}
The following are the main contributions that are presented here:
\begin{enumerate}
    \item \textbf{Expandable Bayesian magnetic mapping}: We propose a Bayesian magnetic mapping framework that supports continual domain growth without basis-function reinitialization, addressing a core limitation of fixed-domain GP methods.
    \item \textbf{Hard physics-structured representation}: We introduce a scalar-potential BNN formulation that enforces curl-free structure by construction rather than through soft constraints.
    \item \textbf{Online robotic deployment}: We develop a practical Bayesian inference and continual learning strategy and validate it on a live ground robot equipped with a hybrid quantum magnetometer, with code and datasets released publicly. 
\end{enumerate}

\section{RELATED WORK}\label{sec:bnn_related_work}

\textbf{\textit{Uncertainty Aware Representations:~}} While GPs provide principled uncertainty, their scalability is limited by the fixed basis-function set required for sparse Hilbert-space approximations, with sequential Hilbert-space GPs updating a fixed basis recursively rather than expanding it \cite{solin_modeling_2018}. Addressing this, \cite{kok_scalable_2018} used a tiled on-demand expansion with no retraining, while \cite{menzen_large-scale_2023} used kernel interpolation to scale up regression in continuously growing maps. \cite{abdul-raouf_large_2024} alternatively addressed this by distributing the regression across multiple gradient-deterministic conditional training (G-DTC) experts, aggregated via a local Bayesian committee machine (LBCM), thereby enabling large-domain mapping. Tile- and expert-based expansion fit separate local models \cite{kok_scalable_2018,abdul-raouf_large_2024}, so the combined field is not guaranteed to be continuous or curl-free across model boundaries. Parallel efforts have explored neural-network alternatives to GPs for magnetic-field modeling. In \cite{pollok_magnetic_2023}, physics-constrained GANs were employed to interpolate and extrapolate magnetic fields, while \cite{khatib_robotic_2023} used generative inpainting via the DeepFill model to bypass the computational cost of GP inference. 

\textbf{\textit{Physics Constrained Learning: ~~}}Several extensions to physics-informed neural networks (PINN) have been proposed to address this uncertainty gap. Epistemic PINNs (E-PINNs) augment the base PINN with an auxiliary network that estimates the epistemic uncertainty associated with each prediction \cite{jacob_e-pinns_2025}, providing a practical route to uncertainty quantification without abandoning the soft-constraint training paradigm. Bayesian PINNs (B-PINNs) take a more principled approach by placing a posterior distribution directly over the network weights \cite{yang_b-pinns_2021}, much like a traditional BNN, yielding well-characterized uncertainty estimates. However, because B-PINNs still encode physics as soft loss-based constraints rather than hard structural constraints, they cannot guarantee physical consistency across the learned field. 

\textbf{\textit{Fast and Continual Uncertainty Aware Learning:~~}}Approximate Bayesian inference methods offer an intermediate between full GP posteriors and deterministic neural networks. Gal and Ghahramani demonstrated that MC Dropout approximates a deep GP posterior at inference time through stochastic dropping of neurons, providing a computationally efficient uncertainty estimate without explicit weight distributions \cite{gal_dropout_2016}. \cite{hernandez-lobato_probabilistic_2015} introduced Probabilistic Backpropagation (PBP), which propagates uncertainty through network layers by maintaining a Gaussian approximation over weights, and reported better-calibrated estimates than MC Dropout. While GPs can use recursive priors with Bayesian updating \cite{solin_modeling_2018}, continual learning methods for neural networks retain a subset of past data and inject it into the new training set, commonly known as replaying \cite{rolnick_experiencereplay_neurips2019,chaudhry_tinyer_icml2019}, while Bayesian variants combine this with a stored coreset \cite{nguyen2018iclr-variational}. Using the previous HMC posterior, with a density estimation fit, as the next prior has been found not to prevent catastrophic forgetting with HMC on network weights \cite{kessler_sequential_2023}. We therefore use a spatially stratified replay buffer in place of a recursive prior to facilitate continual learning.

\section{PROBLEM FORMULATION}
\label{sec:problem_formulation}
\subsection{Ambient Magnetic Field}\label{sec:pf_ambient_magnetic_field}
First, the magnetic vector field is described as a function $\mathbf{B}(\mathbf{x}): \mathbb{R}^3 \rightarrow \mathbb{R}^3 $ where $\mathbf{x} \in \mathbb{R}^3$ is the point of interest in space and $\mathbf{B}(\mathbf{x})$ denotes the three-dimensional magnetic field vector at location$~\mathbf{x}$. The field is described as curl-free if it follows the fundamental relation in vector fields:
\begin{equation}\label{eq:curl-free}
    \nabla\times\mathbf{B} = \mathbf{0}
\end{equation}

 The field $\mathbf{B}$ can be alternatively described as a scalar potential where the gradients give us the expanded field
 \begin{equation}\label{eq:line_integral}
     \mathbf{B} = -\nabla\varphi(\mathbf{x}) ,~~ \varphi:\mathbb{R}^3 \rightarrow \mathbb{R}
 \end{equation}

 \subsection{Workspace and Map}
The workspace is defined as $\mathcal{W} \subset \mathbb{R}^3$. The map built is an interpolated field map within the bounds of the collected data $\mathcal{D}=\left\{(\mathbf{x}_k,\mathbf{y}_k)\right\}_{k=1}^{N}$, where $\mathbf{y}_k$ is the sensed magnetic field at $\mathbf{x}_k$ and $N$ is the number of data points. However, it is noted that the mobile robot's motion is restricted to 2D because a ground robot performs the mapping.

We exploit \eqref{eq:curl-free} and \eqref{eq:line_integral} for magnetic fields; the scalar potential is inferred instead of predicting the three individual fields:
 \begin{equation}
 \begin{aligned}
     \varphi &= f(\mathbf{x}) \\ 
     \mathbf{B} &= -\nabla f(\mathbf{x})
 \end{aligned}
 \end{equation}
 where $f(\cdot)$ is the learned functional predictor.
 
\noindent\textbf{\emph{Problem statement:}} Given a sparse set of magnetometer measurements $\mathcal{D} = \{(\mathbf{x}_k, \mathbf{y}_k)\}_{k=1}^{N}$ collected over a workspace $\mathcal{W} \subset \mathbb{R}^3$, the goal is to learn a continuous functional predictor $f: \mathbb{R}^3 \rightarrow \mathbb{R}$ that infers the scalar magnetic potential $\varphi$ at any query location $\mathbf{x}^* \in \mathcal{W}$, such that the derived field $\mathbf{B} = -\nabla\varphi(\mathbf{x})$ satisfies the physical constraints in \eqref{eq:curl-free} and \eqref{eq:line_integral} and approximates $\mathbf{y}^*\approx \mathbf{B}(\mathbf{x}^*)$. Rather than producing a point estimate, $f$ is parameterized as a Bayesian Neural Network (BNN) that maintains a posterior distribution $p(\varphi(\mathbf{x}^*)|\mathcal{D})$ that induces a posterior over the magnetic field $\mathbf{B}(\mathbf{x}^*) =-\nabla_{\mathbf{x}^*}\varphi(\mathbf{x^*}) $, yielding a mean estimate $\mathbb{E}\left[\mathbf{B}(\mathbf{x}^*)\right]$ and uncertainty $\mathrm{Var}\left[\mathbf{B}(\mathbf{x}^*)\right]$ at each query point. The formulation must remain valid under four conditions: ($i$) \textbf{smooth domain expansion}, where $\mathcal{W}$ grows smoothly as the platform explores previously unmapped regions; ($ii$) \textbf{continuous updating}, where the posterior is revised sequentially as new measurements arrive through spatially stratified data replay; ($iii$) \textbf{quantified uncertainty}, where the predictive uncertainty is evaluated against held-out data; and ($iv$) \textbf{bounded per-update cost and memory}, set by the size of the replay buffer.

\section{Bayesian Expandable Ambient Magnetic Mapping (BEAMM)}
Bayesian expandable ambient magnetic mapping (BEAMM) utilizes a physics-constrained Bayesian neural network to model the ambient magnetic field, with deployable inference enhanced by Hamiltonian Monte Carlo, a MAP-centered prior with fan-in variance, and a stratified replay buffer to support continual learning. 

\subsection{Bayesian Neural Network (BNN)}
A BNN \cite{neal_bayesian_1996,jospin_hands-bayesian_2022} places a prior $p(\theta)$ over network weights $\theta$, yielding a posterior $p(\theta\mid\mathcal{D})$ and predictive distribution $p(\mathbf{y}^*\mid\mathbf{x}^*,\mathcal{D})$ via \eqref{eq:network_params}--\eqref{eq:predictive_posterior}: 
\begin{align}
    \theta& \sim p(\theta) \label{eq:network_params} \\
    y &= \Phi_\theta (x) + \epsilon \label{eq:network_functional}\\
    p(\theta \mid \mathcal{D})&= \frac{p(Y|X,\theta)p(\theta)}{p(Y\mid X)}\label{eq:bayes_posterior}\\
    p(\mathbf{y}^*|\mathbf{x}^*,\mathcal{D}) &= \int_\theta p(\mathbf{y}^*\mid \mathbf{x}^*, \theta) p(\theta\mid \mathcal{D}) d\theta
    \label{eq:predictive_posterior}
\end{align}
where $p(\mathbf{y}^*\mid\mathbf{x}^*,\theta) = \mathcal{N}\left(\mathbf{y}^*;-\nabla\varphi(\mathbf{x}^*;\theta),\sigma^2I\right)$, is the Gaussian likelihood with $\sigma^2$ the measurement noise variance which $\epsilon$ consumes. Both the posterior and predictive distributions are high-dimensional and non-convex (multi-modal), which are intractable in closed form \cite{neal_mcmc_2011,blundell_weight_2015}.

\subsection{Physics Constrained Bayesian Neural Network}\label{sec:physics-informed-bnn}

Rather than imposing physics as a soft constraint \cite{liu_physics-informed_2025,livermore_reconstructions_2024}, BEAMM parametrizes the field in terms of a scalar potential, enforcing curl-free constraints as a hard structural constraint. Following the definitions in Sec. \ref{sec:pf_ambient_magnetic_field}, we model the three vector fields as a scalar potential $\varphi$, forcing the functional predictor to predict curl-free fields, defining a modified predictive distribution as:
 \begin{equation}
p(\varphi^{*}|\mathbf{x}^*,\mathcal{D}) = \int_\theta p(\varphi^*\mid \mathbf{x}^*, \theta) p(\theta\mid \mathcal{D}) d\theta
 \end{equation}
The gradient of the output $\varphi^*$ will give the recovered three-dimensional field:
\begin{equation}
    \mathbf{B}(\mathbf{x}^*;\theta) = -\nabla_{\mathbf{x}^*} \varphi (\mathbf{x^*};\theta)
    \label{eq:scalar_potential_gradient}
\end{equation}

For the specific activation of each neuron, a \emph{Softplus} activation was used over a traditional \emph{ReLU} (rectified linear unit) due to the requirement of differentiability of $\varphi$ to recover the magnetic field $\mathbf{B}$, making 
\emph{Softplus} the natural choice due to the boundedness, smoothness, and differentiability of the function.

\subsection{Predictive and Posterior Approximation}\label{sec:hmc}

We use a Hamiltonian Monte Carlo (HMC) sampler \cite{neal_mcmc_2011} to draw samples $s \in\left\{1,2,\dots,S\right\}$ from the target posterior distribution $p(\theta\mid \mathcal{D})$ by augmenting the parameter space with momentum variables $\mathbf{r}\sim\mathcal{N}(0,\mathbf{M})$ where $\mathbf{M}$ is a mass matrix. The Hamiltonian dynamics guide the system:
\begin{equation}
    H(\theta,\mathbf{r}) = U(\theta) + K(\mathbf{r})
    \label{eq:hamiltonian}
\end{equation}
where $U(\theta)$ is the negative log posterior  $\mathcal{L}(\theta) = -\log p(\mathcal{D}\mid \theta) - \log p(\theta)$, which serves as the potential energy term in the Hamiltonian system, and $K(\mathbf{r})$ is the kinetic term. The continuous sampler evolves constrained by Hamilton's equations, which are numerically estimated through the leapfrog integrator:
\begin{equation}
\begin{split}
    \mathbf{r}_{t+\frac{1}{2}} & = \mathbf{r}_t - \frac{\tau}{2}\nabla_\theta U(\theta_t), \\ \quad \theta_{t+1} & = \theta_t + \tau \mathbf{M}^{-1}\mathbf{r}_{t+\frac{1}{2}}, \\ \quad \mathbf{r}_{t+1} & = \mathbf{r}_{t+\frac{1}{2}} - \frac{\tau}{2}\nabla_\theta U(\theta_{t+1})
\end{split}\label{eq:leapfrog}
\end{equation}
where $\tau$ is the step size.

The no-U-turn sampler (NUTS) \cite{hoffman_no-u-turn_2014} employs dual averaging to adapt the leapfrog step size $\tau$ automatically, and terminates trajectory integration to adaptively set trajectory length, eliminating the need to tune parameters manually.
\begin{equation}
    (\theta^+ - \theta^-) \cdot \mathbf{r}^- < 0 \quad \text{or} \quad (\theta^+ - \theta^-) \cdot \mathbf{r}^+ < 0
\end{equation}
where $\theta^+$ and $\theta^-$ are the forward and backward trajectory endpoints, respectively. From NUTS, we derive the predictive distribution as part of the particle mean and variance from pooled draws, with predictive variance equal to the latent variance plus the observation noise $\sigma^2$ 

NUTS per-step cost motivates a hybrid strategy that is discussed next.

\subsection{MAP-Initialized Sampling}\label{sec:map_prior}
  Sampling the posterior distribution from a randomized prior is expensive, as the chain must first reach a high-probability region. We therefore initialize the sampler at a fitted solution, the \emph{maximum a posteriori} (MAP) estimate from a flat prior and center a Gaussian prior on it with the variance scaled by the inverse fan-in of each layer, similar to He initialization \cite{he_delving_2015}. In testing, this allowed for short chains to effectively explore the posterior fast. Because the fit uses the same data as the likelihood, the prior is data-dependent, and the data is used twice, making this an empirical Bayes solution.

 The MAP is derived from a least-squares regression of the field on the network. Let $\hat{\theta}$ denote the least-squares fit, which is the MAP estimate under a flat prior. 
 \begin{equation}\label{eq:least_squares}
     \hat\theta=\arg\min_{\theta}\ \frac{1}{N}\sum_{k=1}^{N}\big\|\mathbf y_k-\mathbf B(\mathbf x_k;\theta)\big\|^2
 \end{equation}
It is initialized randomly at $t=0$ and warm-started from the solution of the previous update.

The prior is centered on the MAP estimate $\hat{\theta}$. The variance of the prior distribution is derived from a fan-in variance for each layer. The numerator in the traditional He initialization is 2; however, a tunable parameter $\kappa$ was introduced to enable tighter or looser variance initialization around the MAP estimate. 
 \begin{equation}\label{eq:fan_in_variance}
     v_\ell=\max\!\Big(\frac{\kappa}{n_\ell},\ 0.2\,\tilde{\sigma}^2\Big)
 \end{equation}
$n_\ell$ is the fan-in of layer $\ell$, applied to every weight and bias in the layer, and $\tilde{\sigma}^2 = \sigma^2/q$ is the normalized variance with $q$ as the field scale.

The sampler then targets the posterior given in Sec.\ref{sec:hmc} with the prior above, and is initialized at $\hat{\theta}$. The inference here is approximate. The draws sample the posterior, but it is unknown if they represent the posterior, as the chains are not run to stationarity due to their short samplers. The sampled predictor is evaluated on accuracy and coverage in the experiments.

\subsection{Continual Learning via a Replay Buffer}

Updating on a new batch of data alone causes catastrophic forgetting \cite{kirkpatrick_overcoming_2017,carreno_adapting_2023}; moreover, storing all accumulated data scales as $\mathcal{O}(ND)$ \cite{jospin_hands-bayesian_2022} where $D$ is the dimensionality of observations. To mitigate both, we use a spatially stratified replay buffer \cite{daley2021stratified}, in which stratified samples from previously seen data are added to newly accumulated data, ensuring that prior data informs the sampling procedure.

Let $\mathcal{B}_t$ be a buffer at time $t$ that contains $M$ past measurements. $c(\mathbf{x})=[\mathbf{x}/h]$ is defined as the cell of length $h$ that contains $\mathbf{x}$. Measurements are inserted into the buffer one at a time until the buffer is filled. Then, uniformly selected samples from the most populous cell are removed to ensure an even spread across the collected area.

At update $t$, the likelihood uses the new batch of data together with the buffer $\mathcal{D}_t\cup \mathcal{B}_{t-1}$ to fit $\hat{\theta}$. The buffer is then updated with $\mathcal{D}_{t}$. Take a single sample from $\mathcal{D}_t$ as $z$. The new buffer includes the measurement by $\mathcal{B}'=\mathcal{B}\cup\{z\}$. Two conditions arise here: if $|\mathcal{B}|<M$, $z$ is simply appended; otherwise, by counting the number of samples of $\mathcal{B}'$ in a specific cell $c$, and finding the cell with the highest population of samples,
\begin{equation}
c^* =\arg\max_{c}\ n_c(\mathcal B')
\end{equation}
A sample $z_j$ is removed from the buffer through:
\begin{equation}\label{eq:stratified_rule}
\mathcal B\leftarrow\mathcal B'\setminus\{z_j\},
\end{equation}
where $z_j\sim\mathrm{Unif}\big\{z_k\in\mathcal B' : c(\mathbf x_k)=c^* \big\}$. This ensures stratification, preserving the diversity of the measurements in the buffer. This is done recursively to ensure the measurements are sufficiently diverse to partially mitigate catastrophic forgetting.

An overview of the entire system is given in Algorithm 1.
\begin{algorithm}[t!]\label{alg:replay_buffer}
 \textbf{Input:} batches $\mathcal{D}_{t} = \left\{\mathbf{x}_t,\mathbf{y}_t\right\}$ for $t=1,\dots,T$; buffer capacity $M$; cell size $h$; query points $\mathbf{x}^*$

\textbf{Output:}  $\mathbb{E}\left(\mathbf{B}_t(\mathbf{x}^*)\right)$, $\mathrm{Var}(\mathbf{B}_t(\mathbf{x}^*))$
\begin{algorithmic}[1]
\State Initialize the replay buffer: $\mathcal{B}_0 \leftarrow \emptyset$.

\For {$t=1,2,\dots, T$}
 \State Form the data to be used for this update $\mathcal{D}\leftarrow \mathcal{D}_t\cup\mathcal{B}_{t-1}$
 \State Fit $\hat{\theta}$ via the least squares method \eqref{eq:least_squares} starting from the previous MAP estimate $\hat{\theta}_{t-1}$
 \State Set the prior $p(\theta) = \mathcal{N}(\hat{\theta},\mathrm{diag}(v_l))$ with the fan-in prior variance \eqref{eq:fan_in_variance}
 \State Initialize the sampler at $\hat{\theta}$ and draw $S$ samples $\theta^{(s)}$ from the posterior using the leapfrog integrator \eqref{eq:leapfrog}
 \State For each draw recover the field $\mathbf{B}(\mathbf{x}^*;\theta^{(s)})$ via \eqref{eq:scalar_potential_gradient}
 \State Update the buffer by inserting the samples of $\mathcal{D}_t$ into $\mathcal{B}_{t-1}$ one at a time using \eqref{eq:stratified_rule} to obtain $\mathcal{B}_t$
\EndFor
    \caption{Continual mapping with MAP-initialized sampling and stratified replay}
\end{algorithmic}
\end{algorithm}

\section{EXPERIMENTAL SETUP}
The simulated experiments consist of running ablations on a curl-free dataset generated using the architecture described by \cite{solin_modeling_2018} and direct calibration trends using datasets generated by \cite{abdul-raouf_large_2024} with two state-of-the-art physics-constrained algorithms \emph{G-Hilbert} \cite{solin_modeling_2018}, and \emph{G-DTC} \cite{abdul-raouf_large_2024}. The hardware experiments to validate deployability and expandable mapping were conducted on a ground robot equipped with a QUSpin QTFM magnetometer, which is a hybrid scalar-vector optically pumped magnetometer with a $140~\mathrm{Hz}$ sampling rate and a sensitivity of $< 0.1~\mathrm{n}\mathrm {T}/\sqrt{\mathrm{Hz}}$.

BEAMM's tunable network parameters are given in Table \ref{tab:beamm_parameters} and differences between simulation and hardware are indicated as well. BEAMM uses a multi-chain sampler where 4 individual networks are initialized with their own MAP estimate, with 10 draws each, to give 40 total samples, which were chosen from a comparison of one, two and four networks. The data are normalized using shared-axis normalization rather than per-axis normalization, with a single length scale $\hat{\mathbf{x}}=\mathbf{x}/L$ with $L=0.5~\mathrm{m}$ and field scale $\hat{B}=(B-\bar{B})/q$. This is to ensure that the field remains curl-free, where per-axis normalization fails to enforce the curl-free constraint in physical units once normalization is reversed.

Performance is measured by mean squared error (MSE) and root-mean squared error (RMSE). Calibration is evaluated using mean standardized log loss (MSLL) and  $1\sigma$/$2\sigma$ coverage. MSLL sums the three components relative to a Gaussian fitted to the training labels, and coverage is the share within the $1\sigma/2\sigma$ predictive intervals, scored on the stated basis. Additional metrics are curl residual $\frac{\|\mathrm{curl} ~B\|}{\|\nabla B\|}$, and retention on visited regions through earliest region ratio, which measures the error on early regions on the latest update divided by the error at the region right after observation and backward transfer (BWT) which is the average over earlier regions of the performance after the last update minus the performance right after the region was observed.

\begin{table}[t]
    \centering
    \caption{BEAMM network parameters}
    \begin{tabular}{p{4cm}|c}
    \hline\hline
        Parameter & Value  \\\hline
         Network & $3\rightarrow 128 \rightarrow 128 \rightarrow 1$\\
         Activation Function & \emph{Softplus}\\\hline
         Network $\times$ draws & $4\times10=40$\\\hline
         Leapfrog Steps, burn-in, target accept & $15,10,0.8$\\\hline
         Initial NUTS Step Size ($\tau$) & $3\times10^{-6}$\\\hline
         Initial Fit & Adam, LR $1e-3$, $2000$ steps$^1$\\\hline
         Prior Variance $c$, floor& $2.5,0.2\sigma^2$\\\hline
         Replay Buffer $M$, cell $h$ & $800, 0.5~\mathrm{m}$\\\hline
         \multirow{2}{*}{Length Scale $L$, Field Scale $q$} & Simulation: $0.5~\mathrm{m},5~\mu\mathrm{T}$\\
         & Hardware: $0.5~\mathrm{m}, 27~\mu\mathrm{T}$\\\hline
         \multirow{3}{*}{Noise Variance $\sigma^2$} & Simulation: $0.04~\mu\mathrm{T}$ dipole,\\& 0.01 Table \ref{tab:ablation}\\
         & Hardware: $0.005~\mu\mathrm{T}^2$\\\hline
         Batch & Hardware: $200$ samples at $5~\mathrm{Hz}$\\
         \hline\hline
    \end{tabular}
    \label{tab:beamm_parameters}
\end{table}

\subsection{Simulation Setup}
For ablative studies to validate each part of the architecture, a simulated dataset was generated using the G-Hilbert architecture with the following parameters: 1) $\sigma^2_{\mathrm{noise}} = 0.01$, 2) $\sigma^2_{\mathrm{SE}}=1.0$, 3) $l_{\mathrm{SE}}=1.0$, 4) $\sigma^2_{\mathrm{const}}=0.3$, and 5) $m = 4096$. 

For comparative performance evaluation of the algorithms, \cite{abdul-raouf_large_2024} provided three simulated datasets: \emph{Simu1D}, \emph{Simu2D}, and \emph{Simu3D}. These datasets are generated through the use of a physics-constrained (see Sec. \ref{sec:pf_ambient_magnetic_field}) zero-mean Gaussian process in a $3\times3\times3~\mathrm {m}^3$ box, with each dataset consisting of $1000$ noisy training data points and a shared $ 100$-point test data set. As the names suggest, each dataset is constrained to 1D,2D, and 3D, respectively, providing varied coverage for the network to train on. The component ablated experiments are verified on a noise-free grid generated via \cite{solin_modeling_2018}, with 800 training points on a 9261-point test grid. The ablations were completed on 10 noise seeds, with a single chain, a burn-in of 10, and 300 total draws. Continual experiments use new datasets generated with a simulated dipole field for spiral, lawnmower, and revisit paths all of which are included in the released dataset.

\subsection{Hardware}

For hardware experiments, the mapping and interpolation system was run on a Clearpath TurtleBot4 with ROS 2 \cite{macenski_robot_2022} with a quantum QUSpin QTFM scalar-vector hybrid magnetometer in a lab outfitted with motion-capture cameras to provide accurate position and rotational measurements. To account for computational requirements, such as the number of CUDA cores for Torch-based inference, an NVIDIA Jetson Orin was set to the \verb|MAXN_SUPER| power mode and connected to the robot's hardware to run neural inference more efficiently. 

For the hardware tests, the noise variance was set to $0.005~\mu T^2$, a hard-iron offset of $27~\mu T$, and a batch of 200 samples formed $\mathcal{D}_t$ at $5~\mathrm{Hz}$. The robot was programmed to drive along three paths at a velocity of $0.1~\mathrm{m/s}$: a square spiral path that extended in both $ x$ and $ y$ by a factor of $0.15 ~\mathrm{m}$, a lawnmower path extending across the $ x$-axis, and a random walk. Each path was about $80~\mathrm{m}$ and took $13$ minutes to complete. A Stanley controller was used to follow the path and maintain good tracking \cite{hoffmann_autonomous_2007}. 

As a reference, a pre-surveyed grid map with $375$ points at a single heading was used, then compared against the predictive map transformed to the required heading. The maps generated by BEAMM on hardware were compared against G-Hilbert, G-DTC, and G-DTC+LBCM, with hyperparameters tuned from a pilot run; post-experimental parameter variants were also tested and are labeled in the results accordingly.

\section{RESULTS AND DISCUSSION}
Tables \ref{tab:simu_performance_results}--\ref{tab:hardware} support the central claims of this paper, where we show a Bayesian predictive neural network for magnetic fields that supports smooth domain expansion, continuous updating with bounded forgetting, quantified uncertainty, and bounded per-update cost and memory. These are listed under a \textcolor{beamm_text}{\emph{Key Finding} \textbf{(KF)}} heading for each listed claim.
\begin{figure}[t]
    \centering
    \includegraphics[width=\linewidth]{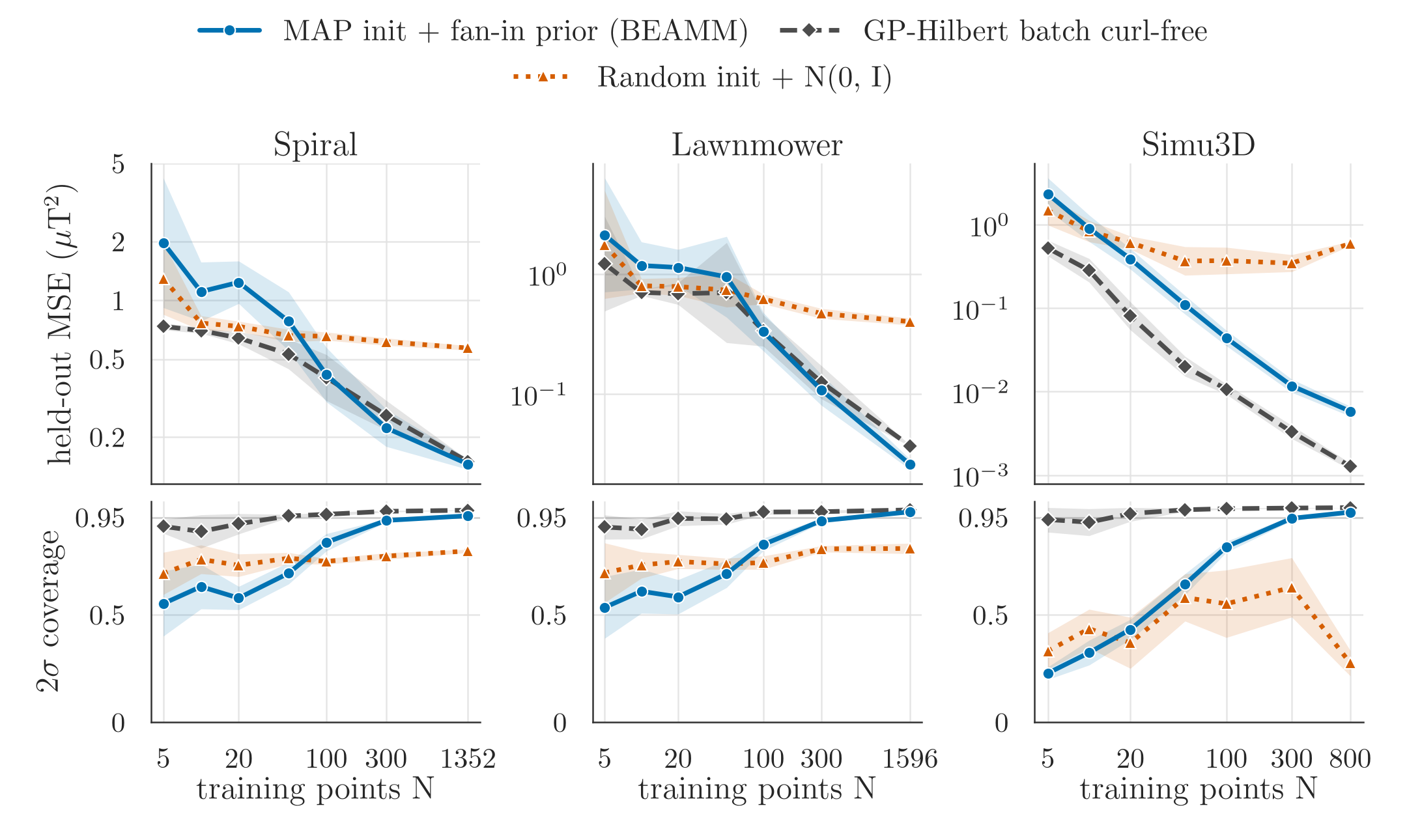}
    \caption{Test data MSE (top) and $2\sigma$ coverage (bottom) versus number of training points $N$. Each fit is batched on random subsets of the training data for 10 seeded runs.}
    \label{fig:msll_vs_training_points}
    \vspace{-15pt}
\end{figure}

\begin{figure*}[!t]
    \includegraphics[width=\linewidth]{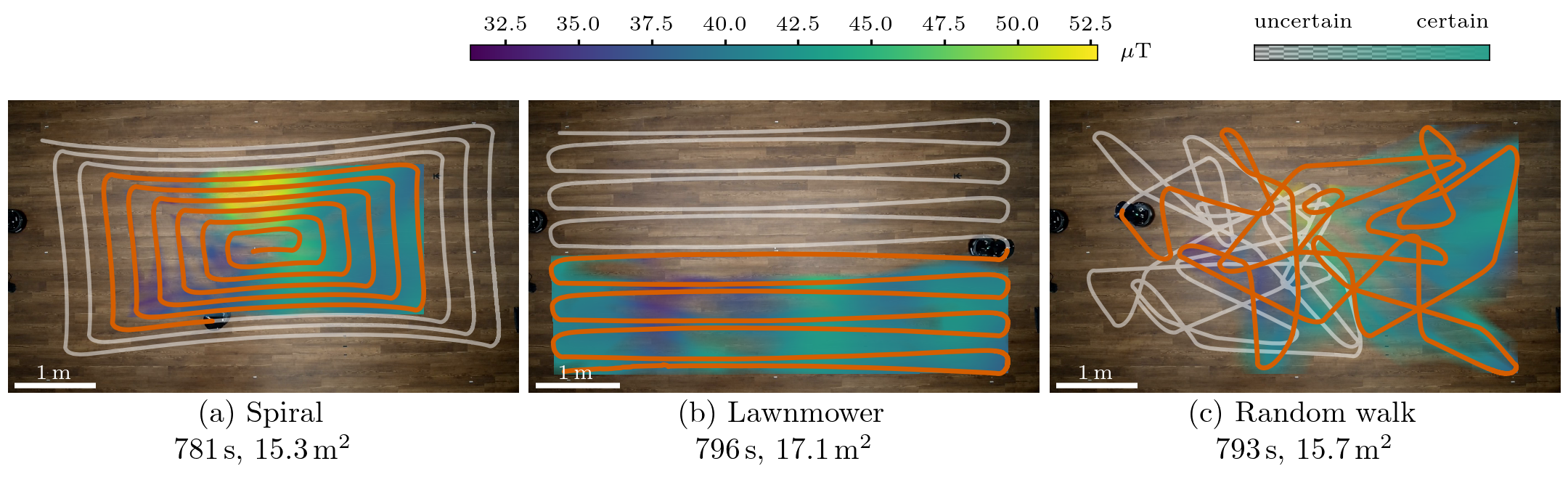}
    \caption{BEAMM magnetic field interpolation over three different paths: (a) Spiral path, with a run time of $781~\mathrm{s}$ and area of $15.3~\mathrm{m^2}$; (b) Lawnmower, with a run time of $796~\mathrm{s}$ and area of $17.1~\mathrm{m^2}$; (c) Random walk, with a run time of $793~\mathrm{s}$ and area of $15.7~\mathrm{m^2}$. Transparency encodes predictive uncertainty. The domain expansion is clearly seen in (b), with BEAMM predicting the lower half of the map and continuously expanding its domain until it covers the full map.}
    \label{fig:hardware_run}
    \vspace{-15pt}
\end{figure*}    

\subsection{Simulation}\label{sec:simulation_results}
 Table \ref{tab:simu_performance_results} compares BEAMM, fitted as a batch (mean $\pm$ sd over 10 sampler seeds), with G-DTC and G-Hilbert numbers taken from \cite{abdul-raouf_large_2024}. On these GP-generated sets, BEAMM's MSE is $1.5-1.8\times$ higher, and its MSLL is $0.5-1.5~\mathrm{nats}$ worse than both GPs. Scored against noisy test targets with known noise variance, BEAMM's $68\%/95\%$ coverage is $67.5-69.3\%/94.6-95.9\%$, similar to G-Hilbert, quantifying uncertainty with competitive accuracy.

\textcolor{beamm_text}{(\textbf{KF\#1}) The MAP and scalar potential additions to the BNN improve predictive performance relative to a random start and separate fields.} Table \ref{tab:ablation} ablates the physics constraint described in Sec. \ref{sec:physics-informed-bnn} and the MAP-initialized fan-in variance prior introduced in Sec. \ref{sec:map_prior}. With MAP initialization, the scalar potential lowers the MSE from $22.5\rightarrow5.88\times10^{-3}\mu \mathrm{T}^2$ and MSLL from $-4.50\rightarrow-6.90$ relative to the separate component BNN. Random initialization has about $20-100\times$ higher MSE, which shows what a short-chain cannot do from a random start. A MAP fit plus the fitted noise term, with no sampler, matches BEAMM on MSE, MSLL, and coverage, but it requires a fitted noise term, which generally requires the sampler to converge. The coverage above nominal is expected as the noisy predictive uses the known noise variance and is scored against noise-free targets. Fig. \ref{fig:msll_vs_training_points} shows MSE and $2\sigma$ coverage against the number of training points. On the spiral and lawnmower trials, BEAMM and the batched G-Hilbert are comparable after $N\approx100$. On Simu3D, the GP is lower at every N. At $N\leq50$, the GP is lower on all three sets, and BEAMM's coverage is at $0.23-0.55$ at $N=5$ and reaches about $0.95$ at $N\geq300$.

\begin{table}[t]
\centering
\caption{Comparative results for BEAMM with 10 seeded runs against G-DTC and G-Hilbert (published numbers) on simulated datasets.}
\label{tab:simu_performance_results}
\setlength{\tabcolsep}{2pt}
\renewcommand{\arraystretch}{1.0}
\small
\begin{tabular}{llcc}
\hline\hline
Dataset & Method 
    & \textbf{MSE} ($\mu \mathrm{T}^2$) 
    & \textbf{MSLL}  \\
\hline
\multirow{3}{*}{\emph{Simu1D}} 
    & G-DTC    & $7.7\times10^{-5}$ & $-11.8$ \\
    & G-Hilbert & $7.8\times10^{-5}$ & $-12.3$ \\
    \rowcolor{beamm_orange}& BEAMM   & $1.42\times10^{-4}\pm 1.7 \times10^{-5} $ & $-11.25\pm0.49$\\
\hline
\multirow{3}{*}{\emph{Simu2D}} 
    & G-DTC    & $1.9\times10^{-4}$ & $-11.6$ \\
    & G-Hilbert & $1.9\times10^{-4}$ & $-11.7$ \\
    \rowcolor{beamm_orange}&  BEAMM    & $2.89\times10^{-4}\pm3.0\times10^{-5}$ & $-9.95\pm0.69$\\
\hline
\multirow{3}{*}{\emph{Simu3D}} 
    & G-DTC    & $4.9\times10^{-4}$ & $-11.1$ \\
    & G-Hilbert & $5.1\times10^{-4}$ & $-10.9$ \\
    \rowcolor{beamm_orange}& BEAMM 
               & $8.31\times10^{-4}\pm1.4\times10^{-4}$ 
               & $-7.76\pm1.10$ 
               \\
\hline\hline
\end{tabular}
\vspace{-15pt}
\end{table}

\begin{table}[t]
\centering
\caption{Component-wise ablation on the simulated Simu3D-grid set (10 noise seeds, known noise variance; mean $\pm$ sd). $+\varphi$: curl-free scalar potential (Sec.~\ref{sec:physics-informed-bnn}); $+$MAP: MAP initialization; Sep.\ BNN predicts the three components directly; BEAMM is BNN$+\varphi+$MAP. MC Dropout \cite{gal_dropout_2016} uses the scalar-potential network. MSE in $10^{-3}\,\mu\mathrm{T}^2$. Coverage (\%) is that of the noisy predictive against noise-free targets (68\%/95\% nominal). Curl is the median residual of $|\nabla\times\bar{\mathbf B}|/\|\nabla\bar{\mathbf B}\|_F$ over the test grid (mean over seeds).}
\label{tab:ablation}
\renewcommand{\arraystretch}{1.1}
\setlength{\tabcolsep}{2.5pt}
\small
\begin{tabular}{@{}lcccc@{}}
\hline\hline
\textbf{Variant} & \textbf{MSE} & \textbf{MSLL} & \textbf{Cov.} & \textbf{Curl} \\
\hline
\multicolumn{5}{c}{\textit{Random init}} \\\hline
Sep.\ BNN            & $470\pm12$   & $25.87\pm3.41$ & 23/42 & $1.5{\times}10^{-1}$ \\
BNN $+\varphi$       & $598\pm33$   & $61.07\pm19.18$ & 14/28 & $3.0{\times}10^{-8}$ \\
MC Dropout $+\varphi$ & $171\pm12$  & $-1.55\pm0.22$ & 57/85 & $4.0{\times}10^{-8}$ \\
\hline
\multicolumn{5}{c}{\textit{MAP init}} \\\hline
Sep.\ BNN $+$MAP     & $22.5\pm2.4$ & $-4.50\pm0.34$ & 61/89 & $1.3{\times}10^{-1}$ \\
MAP $+$ noise        & $5.77\pm0.86$ & $-6.92\pm0.13$ & 89/98 & $1.3{\times}10^{-7}$ \\
\rowcolor{beamm_orange}
BEAMM                & $5.88\pm0.91$ & $-6.90\pm0.13$ & 89/98 & $4.0{\times}10^{-8}$ \\
\hline\hline
\end{tabular}
\vspace{-15pt}
\end{table}

\textcolor{beamm_text}{(\textbf{KF\#2}) Replay bounds forgetting without removing it.} Table \ref{tab:continual} compares BEAMM with refits that store all the data and with a recursive and domain-tiled G-Hilbert \cite{solin_modeling_2018,kok_scalable_2018}. BEAMM's MSE is lower than Tiled G-Hilbert on all four sets, and lower than recursive G-Hilbert on spiral, lawnmower, and revisit. It is also lower than the warm refit on three sets, but higher on revisit (20.7 vs. 14.3), and only lower than the cold refit on Simu3D. The earliest region ratio for BEAMM is 1.54 on lawnmower and 0.75 on revisit, against 0.11--0.14 for the refits on revisit.

\textcolor{beamm_text}{(\textbf{KF\#3}) The scalar potential BNN provides a smooth continuous predictive field similar to global predictors.} Table \ref{tab:continual} gives the jump in $\mu\mathrm{T}$ for the Dense Lawnmower across the domain boundaries of a tiled layout, BEAMM's predicted field jumps by $0.0030~\mathrm{\mu T}$ over $2~\mathrm{mm}$ on a single-pass path (the true field changes by $0.0035 ~\mathrm{\mu T}$), against $0.041~\mathrm{\mu T}$ for G-Hilbert style tiling with $1 ~\mathrm{m}$ overlap and $0.53~\mathrm{\mu T}$ without overlap; a global recursive GP gives $0.0026~ \mathrm{\mu T}$. On dense spiral and lawnmower paths, the tiled jump is about $10\times$ BEAMM's. While here the jump is fairly inconsequential, in highly variable fields the jumps in the tiled domain could misrepresent values due to their large overlap.

\begin{table*}[]
\centering
\caption{Continual mapping comparison with $n=10$ noise seeds; standard deviations of the errors are only shown in the error ratios pertaining to a claim. Four datasets are used, \emph{spiral}, \emph{lawnmower}, \emph{Simu3D} and \emph{revisit}. The table reports MSE in $\mathrm{\mu T}^2$; the ratio of errors in the earliest region at the last update to the error just after learning (values above 1 indicate forgetting) is shown only for lawnmower and revisit; and the update wall-clock time on the lawnmower dataset.
         }
\label{tab:continual}
\renewcommand{\arraystretch}{1.1}
\setlength{\tabcolsep}{3pt}

\footnotesize
\begin{tabular}{lcccc|cc|c|c}
\hline\hline
 & \multicolumn{4}{c}{\textbf{Seen MSE} $(10^{-3}\mathrm{\mu T}^2)$} & \multicolumn{2}{c}{\textbf{Ratio}} & \textbf{Tiled Boundary Spikes}&\textbf{Update} \\
\textbf{Method} & Spiral & Lawnmower & Simu3D & Revisit & Lawnmower & Revisit &Jump in $\mathrm{\mu T}$& (s) \\
\hline
G-Hilbert (Recursive) & 33.0 & 91.1 & 1.06 & 55.8 (1.9) & 0.80 (0.08) & 0.54 (0.10) &0.0030& 0.79$^\dagger$ \\
G-Hilbert (Tiled Domain) & 23.4 & 29.8 & 6.01 & 33.6 (1.2) & 0.79 (0.07) & 0.28 (0.06) &0.039& 0.17$^\dagger$ \\
Refit, warm & 20.2 & 22.3 & 9.2 & 14.3 (1.3) & 1.05 (0.13) & 0.14 (0.03)&-- & 2.9 \\
Refit, cold & 14.5 & 7.8 & 4.9 & 6.6 (0.9) & 0.99 (0.13) & 0.11 (0.03) &--& 10.2 \\
BEAMM, 1 network & 18.1 & 17.5 & 7.7 & 30.7 (10.0) & 1.67 (0.38) & 0.90 (0.37) &0.0043& 2.7 \\
\rowcolor{beamm_orange}\textbf{BEAMM}, 4 networks & 14.9 & 12.1 & 4.5 & 20.7 (3.0) & 1.54 (0.29) & 0.75 (0.33) &0.0040& 2.4 \\
\hline\hline
\end{tabular}
\end{table*}
\begin{table*}[t]
\centering
\caption{Hardware results, 15 trials (3 paths $\times$ 5 runs), mean $\pm$ sd across trials (includes path and heading-group differences), $\mu$T. Survey: error against the ground truth survey (375 points, one heading) inside the map; horizontal error after a rotation fitted post hoc to the survey (offset a mocap re-initialization, Sec.~VI-B largely). Noise term in the predictive: BEAMM online 0.07 (native); BEAMM fitted 0.72/0.74/0.41 (regression on its own fit residual, post hoc); HSGP online 0.33 (marginal likelihood, first batch); HSGP offline 1.49 (marginal likelihood, whole trial); G-DTC 1.0 (hand-set). Offline rows run after the trial. Times on a Jetson Orin, map on a $100\times100$ grid; G-DTC times for trial 5 (heaviest case).}
\label{tab:hardware}
\setlength{\tabcolsep}{4pt}
\footnotesize
\begin{tabular}{@{}lcccccc@{}}
\hline\hline
 & \multicolumn{3}{c}{\textbf{Survey error}} & \textbf{Coverage} & \textbf{Per update} & \textbf{Start-up} \\
\textbf{Method} & Horiz. & Vert. & $|\mathbf{B}|$ & 1$\sigma$/2$\sigma$ & (s) & (s) \\
\hline
HSGP, online & $2.37\pm0.08$ & $0.51\pm0.07$ & $0.70\pm0.15$ & 0.31/0.50 & 5.0 & 74 \\
HSGP, offline, fitted noise & $2.31\pm0.04$ & $0.47\pm0.05$ & $0.65\pm0.09$  & 0.78/0.92 & 5.0 & 99 \\
G-DTC, offline & $2.70\pm0.57$ & $0.52\pm0.10$ & $0.86\pm0.34$ & 0.69/0.87 & 69 & 270 \\
G-DTC + LBCM, offline & $1.96\pm0.24$ & $0.54\pm0.10$ & $0.64\pm0.17$  & 0.89/0.97 & 2.7 & 270 \\
\rowcolor{beamm_orange}BEAMM, online & $2.30\pm0.04$ & $0.53\pm0.06$ & $0.73\pm0.10$  & 0.30/0.52 & 14.7 & none \\
\rowcolor{beamm_orange}BEAMM, offline, fitted noise & $2.30\pm0.04$ & $0.53\pm0.06$ & $0.73\pm0.10$  & 0.63/0.86 & -- & -- \\
\hline\hline
\end{tabular}
\vspace{-15pt}
\end{table*}
\subsection{Hardware}
The hardware experiment demonstrates online operational capability and mapping accuracy. A $375$-point grid survey ($3.75\%$ of the $10000$-point prediction grid) at a single heading $\approx90^\circ$ provides ground truth for error calculation for the maps shown in Fig. \ref{fig:hardware_run} and provides values to assess uncertainty calibration as well.

Using the training data collected from the hardware experiment, BEAMM was compared against a sequential HSGP online in a fixed domain, an offline batch HSGP, G-DTC and G-DTC with LBCM. The results are shown in Table \ref{tab:hardware}. The offline HSGP and G-DTC variants are run offline after the fact, whereas BEAMM and the sequential HSGP were run continuously on hardware. The comparison covers 3 different paths, each with 5 trials, a fixed 20 updates per variant, and a 200-sample batch at $5~\mathrm{Hz}$.

Against the surveyed magnetic field, BEAMM's horizontal error is $2.30\pm0.04 ~\mathrm{\mu T}^2$, against $2.37\pm0.08~\mathrm{\mu T}^2$ for the sequential HSGP, $2.31\pm 0.04~\mathrm{\mu T}^2$ for the offline batch HSGP (G-Hilbert), $2.70\pm0.57~\mathrm{\mu T}^2$ for G-DTC and $1.96\pm0.24~\mathrm{\mu T}^2$ for G-DTC with the LBCM. The online coverages were also similar between BEAMM and the HSGP, largely because coverage was measured at a subdomain level rather than across the full surveyed domain, which is required to demonstrate relative accuracy. The offline rows are provided with a fitted noise term computed post-run, achieving $63\%/86\%$ coverage for BEAMM and up to $89\%/97\%$ for the LBCM.

\textcolor{beamm_text}{\textbf{(KF\#4)} BEAMM runs in real-time on an embedded GPU with comparable accuracy to SoTA baselines.} BEAMM takes $14.6~\mathrm{s}$ per update at a $40~\mathrm{s}$ batch interval, using $88~\mathrm{MB}$ of GPU memory, and no fitting step before the first map, which was produced in $\approx55~\mathrm{s}$. The HSGP takes $5~\mathrm{s}$ per update, with most of the time spent rendering the $100\times100$ grid map on the CPU after a $74~\mathrm{s}$ startup fit. G-DTC and LBCM take $69~\mathrm{s}$ and $27~\mathrm{s}$ per update respectively, after a $270~\mathrm{s}$ fit.

Figure \ref{fig:hardware_run} shows the map generated over 3 different paths: \emph{Spiral}, \emph{Lawnmower}, and \emph{Random Walk}. The robot generated the maps online at a rate of one map every $15~\mathrm{s}$. The three paths illustrate the domain expansion of BEAMM online, starting with a smaller domain based on the positional information in the data $\mathcal{D}$. It demonstrates that the robot has continual domain expansion, as shown in the accompanying video on the website.

\section{CONCLUSIONS}
BEAMM demonstrates mapping of the ambient magnetic field using a Bayesian neural network whose domain grows without re-initializing the basis. Through experiments, we found 4 key findings: (i) MAP initialization and scalar potential constraints on the network lowered errors by about $20-100\times$ relative to a random start and lowered MSLL for both additions, (ii) replay from a bounded buffer fixes memory and update time, but does not completely prevent forgetting, where earliest regions' errors grew by $1.5\times$, (iii) A single scalar potential network gives a continuous field without any tile boundaries, with jumps across boundaries equivalent to globally trained predictors ($10\times$ lower than tiled GP mapping), and (iv) BEAMM with 4 short chains runs real time on an embedded GPU with a $14.7~\mathrm{s}$ update time, maintaining accuracy comparable to GP's.
\subsection{Limitations}
Despite its competitive performance, BEAMM inherits limitations of Bayesian neural network approaches: the learned representations and network parameters remain difficult to interpret, making model debugging and hyperparameter tuning time-consuming and more challenging than with kernel-based methods. On GP-generated data, BEAMM is $1.8\times$ worse in terms of MSE than G-Hilbert and G-DTC, indicating weaker performance in certain fields. Replay-only bounds forgetting and does not eliminate it completely, which would cause increased forgetting in expansive environments. Finally, predictive coverage depends on the fitted noise term; using a noise term fitted on the fly yields poor coverage. Fitting to the full dataset improves coverage, but this is a limitation shared by both the neural and GP methods. Future work will investigate computationally efficient approximate inference methods, including closed-form Bayesian updates as shown in GPs. Additionally, extension to 3D aerial platforms and investigation of sensor fusion with IMU data represent promising directions for improving real-world deployment performance.







\bibliographystyle{IEEEtran.bst}
\bibliography{IEEEabrv,references}

\end{document}